\documentclass[12pt]{article}

\usepackage[utf8]{inputenc}
\usepackage[T1]{fontenc}
\usepackage{mathptmx}                 
\usepackage[margin=1in]{geometry}
\usepackage{setspace}
\usepackage{graphicx}
\usepackage{booktabs}
\usepackage{xcolor}
\usepackage[dvipsnames]{xcolor}
\usepackage{amsmath}
\usepackage[hidelinks]{hyperref}
\usepackage[hidelinks]{hyperref}
\usepackage{xcolor}

\usepackage{graphicx}
\usepackage{float}
\usepackage{caption}
\usepackage[super,sort&compress]{natbib}

\begin{document}


\noindent\textbf{Title:} Development and Validation of an Ex Vivo Porcine Uterine Model for Hysteroscopic Myomectomy

\noindent\textbf{Running title:} Ex Vivo Model for Hysteroscopic Myomectomy

\noindent\textbf{Authors:}

\noindent Alejandro O. Chara, MD, MSE\textsuperscript{a},
Sara E. Purdue, BS\textsuperscript{b},
Elizabeth R. Lucas, BS\textsuperscript{c}, Robert J. Webster III, PhD\textsuperscript{b},
Lara F. Harvey, MD, MPH\textsuperscript{d}

\noindent\textbf{Affiliations:}

\noindent\textsuperscript{a} Section of Surgical Sciences, Vanderbilt
University Medical Center, 1161 21st Avenue South,
Nashville, TN 37232, USA

\noindent\textsuperscript{b} Department of Mechanical Engineering,
Vanderbilt University, 2301 Vanderbilt Place,
Nashville, TN 37235, USA

\noindent\textsuperscript{c} Vanderbilt University School of
Medicine, 2209 Garland Avenue, Nashville, TN 37240, USA

\noindent\textsuperscript{d} Department of Obstetrics and
Gynecology, Vanderbilt University Medical Center,
1161 21st Avenue South, Nashville, TN 37232, USA

\noindent\textbf{Corresponding author:}

\noindent Alejandro O. Chara, MD, MSE\\
Section of Surgical Sciences\\
Vanderbilt University Medical Center\\
1161 21st Avenue South\\
Nashville, TN 37232, USA\\
Email: alejandro.o.chara@vumc.org\\
\noindent\textbf{Disclosure statement:}
The authors have no conflicts of interest to disclose.

\noindent\textbf{Funding:} No funding was received for this study.

\noindent\textbf{Prior presentation:} This work has not been previously presented.

\noindent\textbf{Ethical approval:}
This study was approved by the Vanderbilt University Medical
Center Institutional Review Board (IRB \#260781).

\noindent\textbf{Summation:}
An ex vivo porcine uterine model with an embedded hydrogel
fibroid demonstrated favorable surgeon ratings of realism
and potential utility for hysteroscopic myomectomy training
and device evaluation.

\noindent\textbf{Word count:} [2,480]


\newpage
%

\section*{Abstract}

We developed an ex vivo porcine uterine model for hysteroscopic myomectomy and evaluated its anatomic, hysteroscopic, and biomechanical realism and potential utility for surgical training and device evaluation.

We constructed the model using porcine stomach, bladder, and cervix with an embedded hydrogel fibroid. At a university research laboratory, six attending gynecologists and two fellows specializing in complex benign gynecology examined the model externally and hysteroscopically and completed a 15-item questionnaire using a 5-point Likert scale. We measured the dimensions and tensile properties of four models for comparison with published data on human uterine tissue.

A majority of surgeons agreed or strongly agreed on 14 of 15 items, with unanimous agreement on 12. All eight agreed that the model realistically reproduced uterine anatomy, the hysteroscopic appearance of the cavity, tissue texture, tissue response to instruments, and fibroid consistency. Tissue color received the lowest agreement (4/8). All eight considered the model useful for surgical training and device evaluation.

Median model dimensions (ranges) were 6.68 cm (6.21-6.87) in length, 10.41 cm (9.57-11.44) in width, 2.83 cm (2.50-3.25) in anteroposterior diameter, and 1.60 cm (1.52-1.69) in wall thickness. The models were wider than reported human uteri. At high strain, median Young's modulus was 346 kPa for the fibroid and 210 kPa for the uterine wall, yielding a stiffness ratio of 1.65.

Despite differences in width and mechanical properties compared with human uteri, expert assessments support the model's potential use for hysteroscopic myomectomy training and device evaluation.
\newpage
\section*{Introduction}

Hysteroscopic myomectomy offers reduced morbidity compared to laparoscopic or open myomectomy when feasible. Specifically, patients who undergo a hysteroscopic approach experience faster recovery times, decreased postoperative pain, and lower transfusion requirements \cite{laughlinTommaso2020myomectomy, acog2021leiomyomas}.

A significant limitation to hysteroscopic myomectomy is its technical challenge, particularly when fibroids extend into the myometrium. Surgeons must meticulously dissect the plane between the fibroid and the surrounding uterine wall to achieve complete resection while preserving healthy uterine tissue, minimizing bleeding, and mitigating the risk of uterine adhesions. Various models have been developed for hysteroscopy training \cite{bao2024}. 
Plant tissue models are cost effective, but do not replicate the appropriate geometry and are used to practice basic skills \cite{pisat2025,bao2024}. VR simulators are highly realistic, but lack accurate haptic feedback and are very expensive \cite{bajka2009,bao2024}. Non-biological models offer an adequate hysteroscopic view, 
but they do not reproduce realistic tissue interaction \cite{bao2024,janse2014, towner2019,panazzolo2021}. Additionally, few models have undergone formal analysis of their biomechanical properties.

Ex vivo tissue models have been considered the most accurate for modeling haptic feedback and training in several gynecological procedures \cite{wolfe1988,robotichyst2012,huang2024}. Porcine bladder provides a distensible cavity, can reproduce a hysteroscopic view, and provides tactile feedback during tissue resection \cite{pigbladder}. However, simulation of hysteroscopic myomectomy also requires an embedded fibroid \cite{norian2012,complexmodulus2006}. 
Endosim\textregistered\ (Bolton, MA, USA) and Gynesim\textregistered\ (Lexington, MA, USA) have developed commercial animal tissue models for hysteroscopic myomectomy models \cite{endosim,gynesim}; however, they have not been validated by clinicians or compared to human tissue.  


We therefore developed a low-cost, reproducible ex vivo uterine model made from porcine tissue designed to replicate human geometry, embedded fibroids, and distension capabilities. The aim of this study was twofold. First, we sought to assess surgeon perception of the model's realism and utility for hysteroscopic myomectomy training and device evaluation. Second, given the lack of biomechanical data of currently available hysteroscopic models, we measured tissue properties and compared them to published uterus data. 

\section*{Materials and Methods}


\subsection*{Study Design}

This IRB-approved (\#260781) study was performed at a university-based surgical research laboratory affiliated to an academic medical center between November and December of 2026. All participating surgeons provided written informed consent prior to evaluation, and participation was voluntary. 

\subsection*{Model Components}

Porcine stomachs, bladders, and cervices were obtained from Animal Technologies, Inc. (Tyler, TX). 
We selected porcine stomach as it has previously been used to simulate the myometrium and uterine serosa \cite{huang2024}. The porcine bladder provided a distensible cavity with tactile characteristics similar to those encountered during hysteroscopy \cite{pigbladder}. Together, they approximate the layered structure of human uteri. The porcine cervix provided an entry into the cavity. Fibroids were formed from a high-concentration polyvinyl alcohol (PVA) hydrogel, which has previously been used to simulate fibroids \cite{towner2019}.

\subsection*{Preparation of the Model Wall}

To prepare the uterine wall, the porcine stomach is laid flat and the esophagus and gastric antrum are excised. The stomach is opened along the lesser curvature. The antrum and lesser curvature are excluded given the increased thickness of the gastric wall in these regions. The remaining stomach is divided into two pieces. Each piece is trimmed to an oval shape with a length and width of approximately 12 cm and 10 cm, respectively (\textbf{Figure \ref{fig:fibroid_fabrication}C-E}). 

\subsection*{Fibroid Preparation and Attachment}

\begin{figure}[H]
    \centering
    \includegraphics[width=\textwidth]{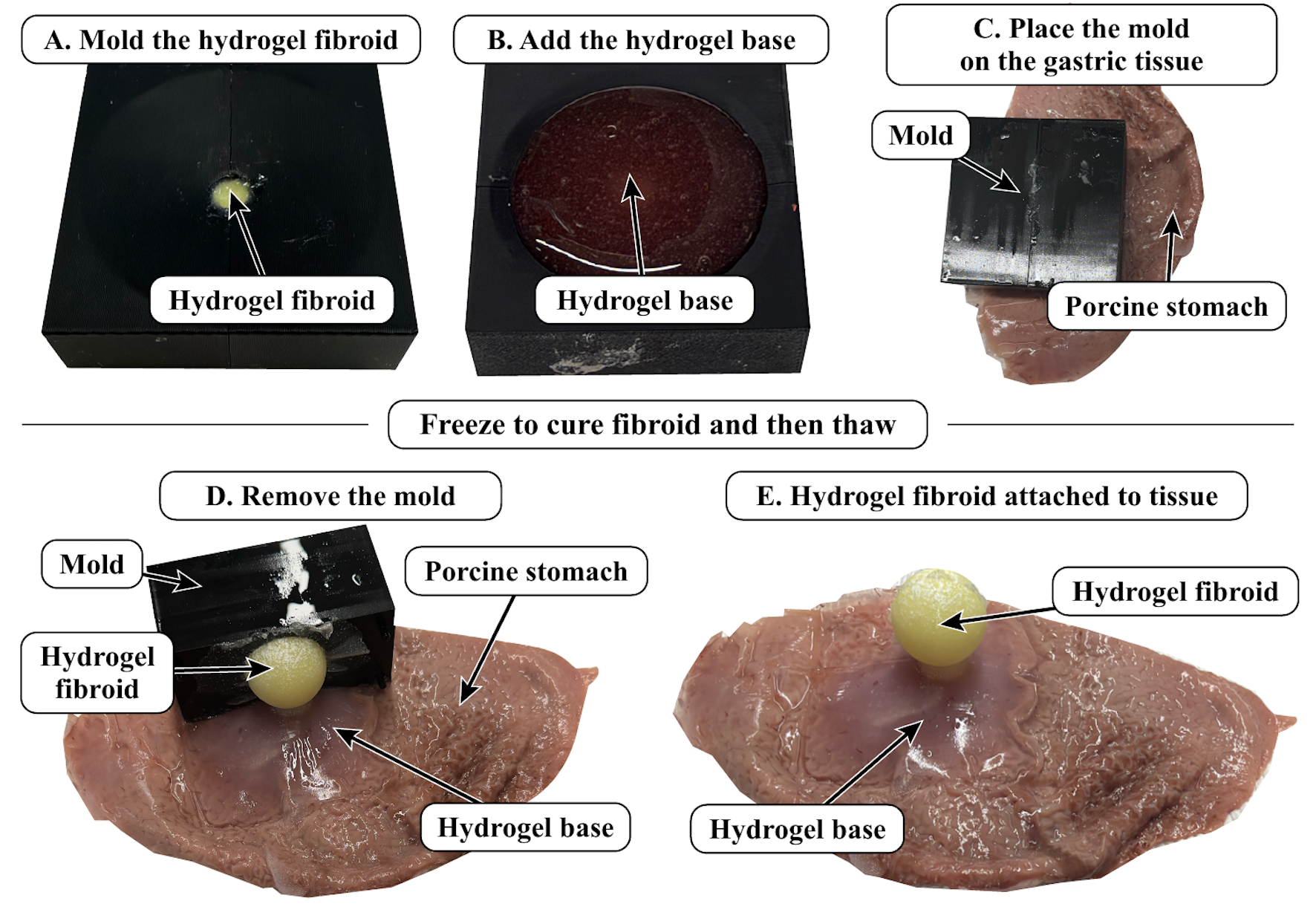}
    \caption{Fabrication and attachment of a hydrogel fibroid to porcine gastric mucosa. (A) PVA containing barium sulfate is poured into a spherical mold. (B) A second layer of hydrogel without barium sulfate
    forms the base. (C) The base is placed in contact with the gastric mucosa. (D) The mold is removed after freezing and thawing. (E) The fibroid remains attached to the gastric mucosa.}
    \label{fig:fibroid_fabrication}
\end{figure}

To create the fibroid, a 20\% PVA solution is prepared using PVA powder and deionized water. Barium sulfate (2.5\% by weight of the total solution) is added for contrast on computed tomography (CT). The solution is dyed pale yellow and poured into a spherical mold with a tapered conical base (\textbf{Figure \ref{fig:fibroid_fabrication}A}). The fibroid mold can be modified to create fibroids of different sizes. We used fibroids measuring 1-3cm in diameter, as these are the most common sizes amenable to hysteroscopic resection. 

A second 20\% PVA solution is prepared without barium sulfate, dyed light red to match the surrounding tissue, and poured directly over the yellow PVA solution prior to curing to form the base of the fibroid (\textbf{Figure \ref{fig:fibroid_fabrication}B}). The base serves as the attachment site to the gastric mucosa and allows the fibroid to be partially embedded. 

The gastric mucosa is then dried and scarified at the intended site of fibroid attachment. The gastric wall is draped over the mold with the scarified surface centered over the base (\textbf{Figure \ref{fig:fibroid_fabrication}C}). Gentle pressure is applied to spread the red PVA solution over the prepared mucosa. The gastric wall and hydrogel are then frozen together for at least 12 hours to cure the hydrogel. 
After removing the mold, the fibroid is securely attached to the mucosa (\textbf{Figure \ref{fig:fibroid_fabrication}D,E}).

\subsection*{Assembly of the Uterine Model}

Once the fibroid is secure, the bladder layer is attached. The urethra of the porcine bladder is resected, and the bladder cut down the middle and splayed open. The bladder is then manually stretched to fit the dimensions of the stomach and draped over the fibroid and stomach. For FIGO Type 0 and Type 1 fibroids, a small slit is made in the bladder over the fibroid, and the bladder is stretched until the fibroid protrudes fully (Type 0) or approximately halfway (Type 1). For Type 2 fibroids, the bladder fully covers the fibroid.

For Type 1 and 2 fibroids, the bladder is first adhered to the fibroid with 2-3 drops of cyanoacrylate adhesive. Type 0 fibroids require no adherance between the fibroid and uterine wall. More adhesive is then applied to the base of the fibroid to create a seal and prevent hydrodissection between the bladder and the mucosa, taking care not to apply the adhesive around the stalk of the fibroid. Lastly, the adhesive is used throughout the mucosa to secure the bladder.

\begin{figure}[H]
    \centering
    \includegraphics[width=\linewidth]{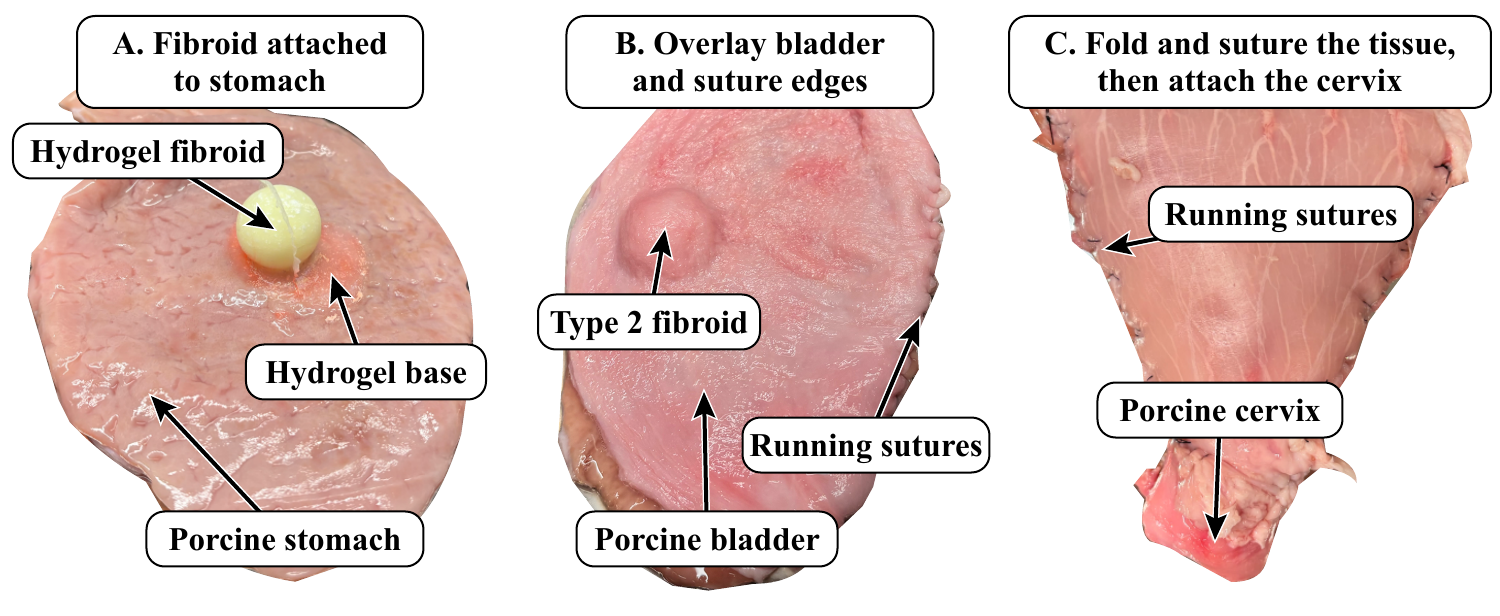}
    \caption{Assembly of the ex vivo porcine uterine model. (A) The hydrogel base anchors the fibroid to the gastric mucosa.
    (B) Porcine bladder tissue is draped over the fibroid to simulate a Type 2 submucosal fibroid and secured to the gastric tissue with a running suture. (C) The tissue is folded and closed with running sutures along both sides to
    form the uterine cavity. A porcine cervix is sutured to the opening at the base.}
    \label{fig:uterine_assembly}
\end{figure}

A 3-0 non-absorbable suture is used to circumferentially secure the edge of the bladder to the stomach (\textbf{Figure \ref{fig:uterine_assembly}B}). The model is then folded in half to create a triangular shape resembling the shape of a human uterus. Starting at the cornua, a 3-0 non-absorbable suture is used to suture each side of the folded model. Each suture throw incorporates the two folded bladder layers and two folded stomach layers to create a watertight seal around the edges of the model. The suture is tied, leaving an opening at the base of the model to insert a porcine cervix. The cervix was then sutured to the model circumferentially to create the final watertight seal (\textbf{Figure \ref{fig:uterine_assembly}C}). 

\subsection*{Step 1. Surgeon Assessment}

\begin{figure}[H]
    \centering
    \includegraphics[width=\textwidth]{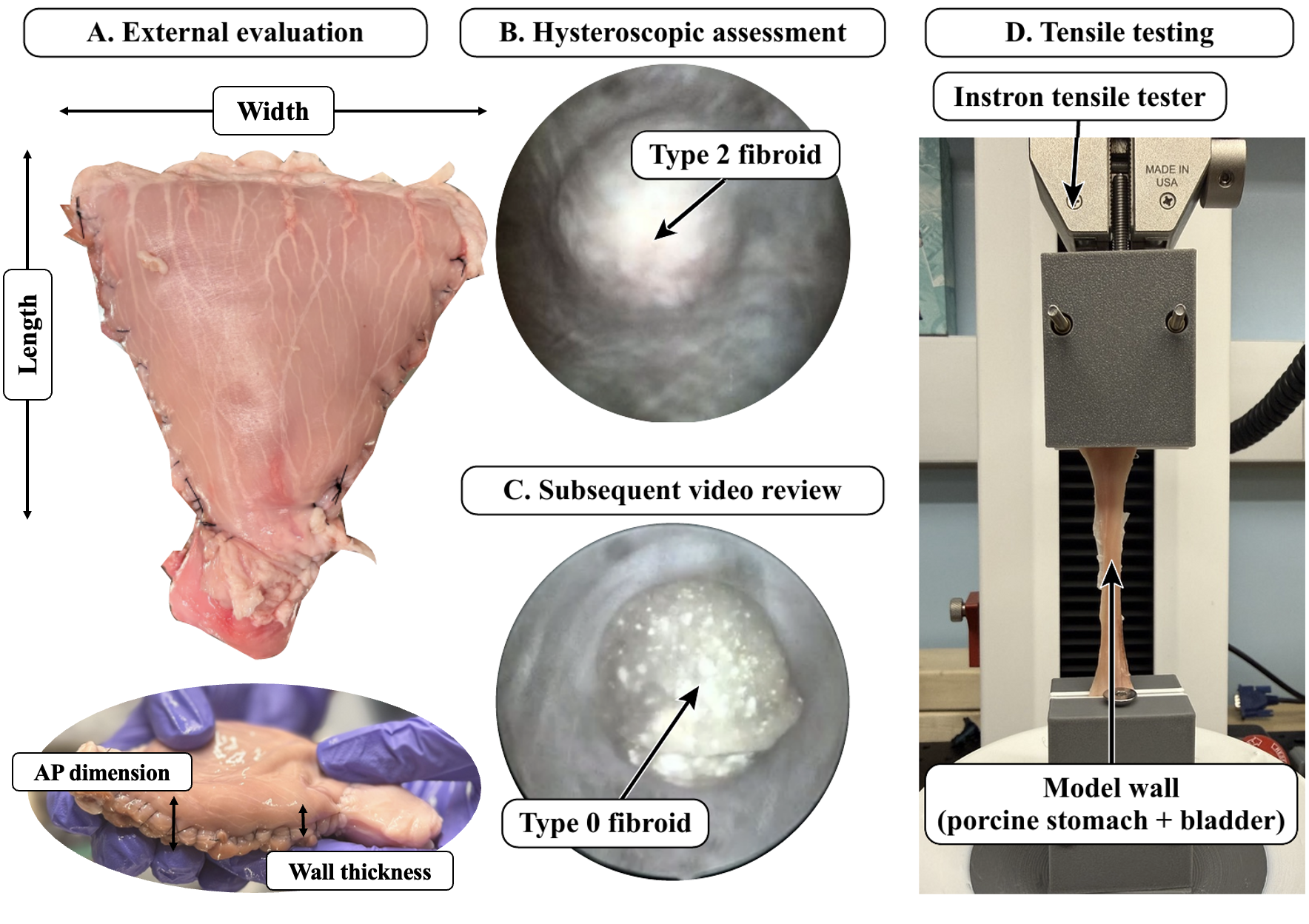}
    \caption{Evaluation of the ex vivo uterine model. (A) External assessment of model. (B) Hysteroscopic evaluation of a Type 2 fibroid by
    participating surgeons. (C) Subsequent video demonstration of a Type 0 fibroid
    resection in a separate model. (D) Tensile testing of the model wall, composed of
    porcine stomach and bladder, using an Instron testing system. AP = Anteroposterior dimension.}  \label{fig:model_testing}
\end{figure}

Complex benign gynecological experts were recruited to evaluate the model. Each participant physically evaluated the model externally, then internally by inserting an endoscope for visualization. For consistency in surgeon evaluation, every participant was presented with the same model, which contained a 1cm-Type 2 Fundal fibroid. Internal evaluation involved sweeping the endoscope throughout the irrigated cavity, as well as tissue manipulation using an endoscopic bimanual robot \cite{ISMR}. 
Participants were then shown a video of a Type 0 fibroid inside a different model. Once they were satisfied with their evaluation, they completed a REDCap survey which included years of practice, annual hysteroscopic case volume, perceived expertise, and prior use of hysteroscopic simulation models. This was followed by a 15-item questionnaire assessing anatomic, hysteroscopic, biomechanical realism, and educational utility. Participants rated each statement on a 5-point Likert scale. Three open-ended questions allowed participants to identify the most realistic aspects of the model, suggest areas for improvement, and provide additional feedback. Surgeon evaluation and biomechanical testing of the
uterine model are illustrated in \textbf{Figure \ref{fig:model_testing}}.

\subsection*{Step 2. Dimensional and Biomechanical Assessment}

Dimensional and biomechanical measurements were performed on four models and compared to published literature on human uterus. External dimensions, including length, width, and anterior-posterior (AP) dimension, as well as wall thickness were measured. 

The uterine wall and fibroid underwent tensile strength testing using a mechanical tester (Instron, Norwood, MA, USA). 
The Young's modulus of both the uterine wall and fibroid were measured at low strain values of 10-20\%. High-strain values were also computed from the steepest region of the stress-strain response. The fibroid to uterine wall stiffness ratio, ultimate stress, and strain at failure was measured and compared to reported values in the literature \cite{rogers2008,omari2015}. 

\subsection*{Statistical Analysis}

Surgeon characteristics were summarized as counts by category. Survey responses were summarized by item as percentages across the five Likert categories. Agreement was defined as a response of ``agree'' or ``strongly agree'' and reported as the number of respondents who agreed out of the total who answered that item. Unanswered items were excluded from the corresponding denominators. Free-text responses were summarized by recurring topic. All analyses were descriptive.

Model dimensions and biomechanical measurements were summarized as medians with ranges across the four models and compared descriptively with published values for the human uterus. 
\section*{Results}


\subsection*{Surgeon Assessment}

Eight surgeons experienced in hysteroscopic procedures participated in this study. Six participants were attendings and two were complex benign gynecologic fellows. 

\begin{figure}[H]
    \centering
    \includegraphics[width=\textwidth]{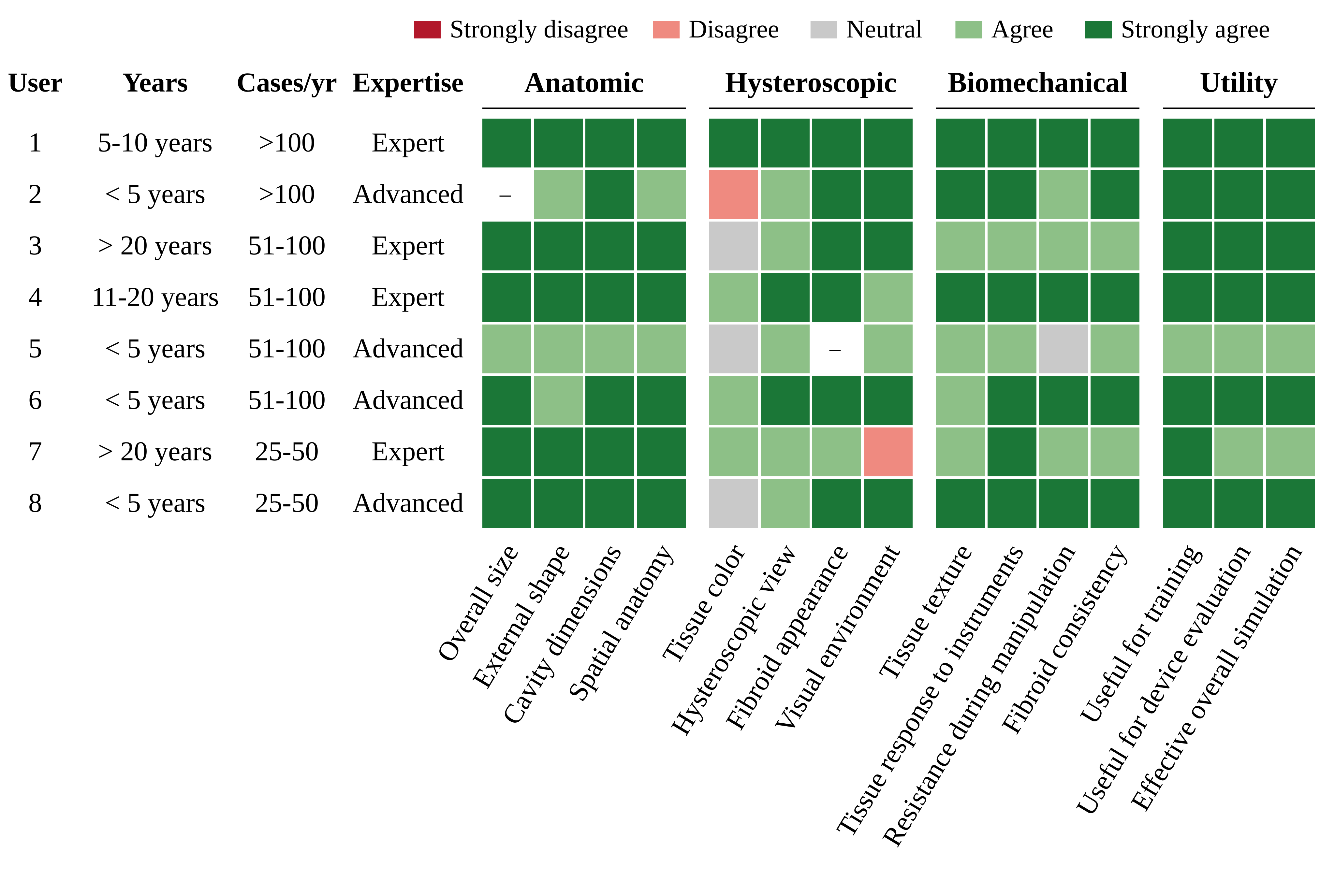}
    \vspace{-1.5cm}
    \caption{Individual surgeon characteristics and survey responses assessing the anatomic, hysteroscopic, and biomechanical realism and educational utility of the uterine model. Each row represents an individual surgeon. Dashes indicate missing responses.}
    \label{fig:all_surgeon}
\end{figure}

\textbf{Figure \ref{fig:all_surgeon}} depicts participant demographic and individual questionnaire answers. All eight participants rated themselves as experts or advanced in hysteroscopic surgery. Six performed at least 51 hysteroscopic procedures annually, including two who performed more than 100. Seven participants had previously used hysteroscopic simulation models, with the most common being a commercial synthetic model. 

\begin{figure}[H]
    \centering
    \includegraphics[width=\textwidth]{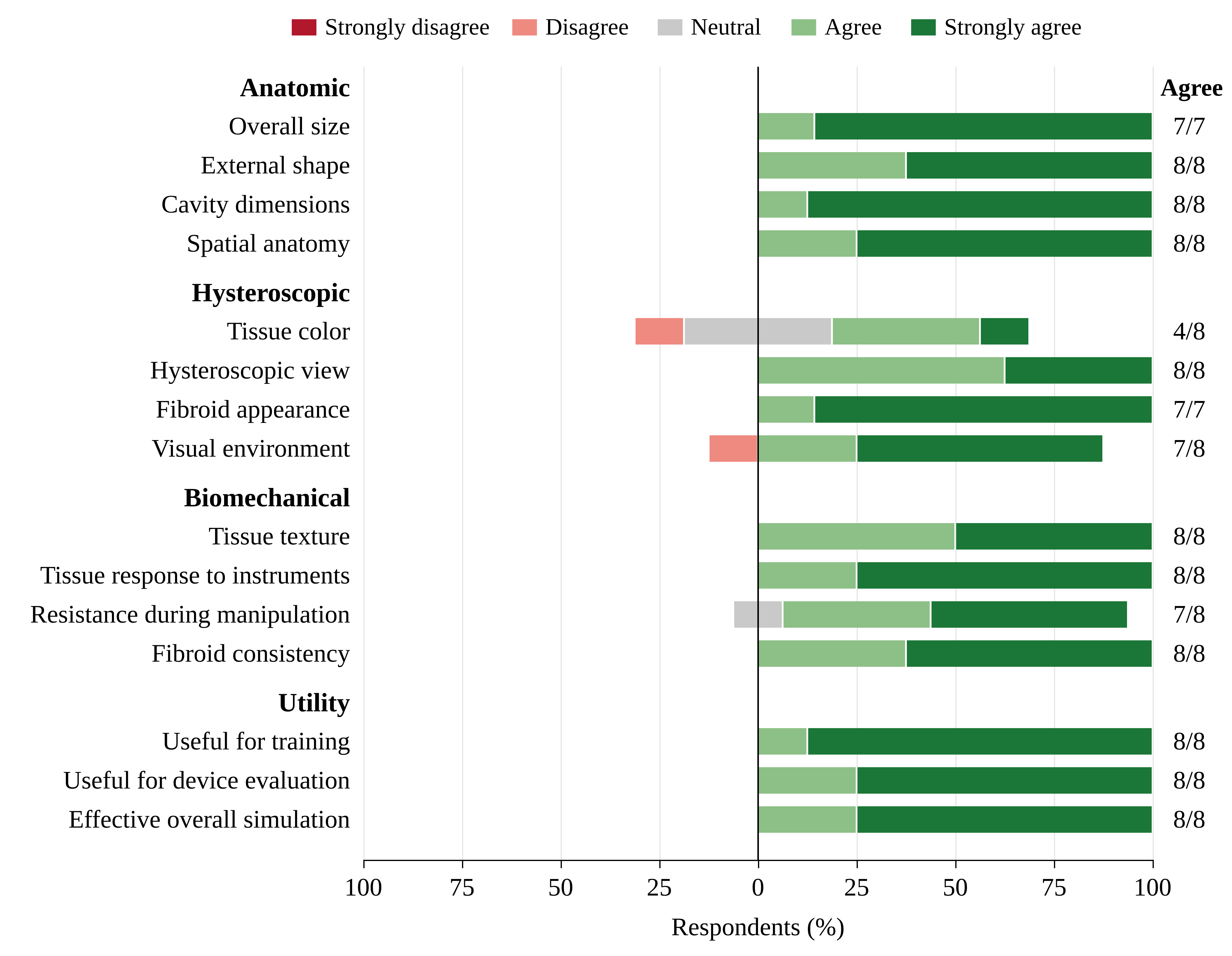}
    \vspace{-1.25cm}
    \caption{Aggregate distribution of surgeon responses across the four evaluation domains using a five-point Likert scale. Agreement is reported as the number of participants who agreed or strongly agreed relative to the total number of respondents for each item.}
    \label{fig:likert}
\end{figure}

\textbf{Figure \ref{fig:likert}} demonstrates the overall distribution and degree of agreement for each survey item. A majority of participants agreed or strongly agreed on 14 of the 15 items across all available responses. Agreement was unanimous for the model size, shape, cavity dimensions, and spatial anatomy being accurate to a human uterus. The model was unanimously rated as representative of the hysteroscopic view and fibroid appearance experienced in a real clinical case. Seven of eight participants agreed that the overall visual environment was realistic. Tissue color was the least representative, with four of eight participants agreeing that it was representative of human tissue. 

After manipulating the tissue, all participants agreed that the tissue texture, tissue response to instruments, and fibroid consistency were accurate. Seven of eight participants agreed that the model resistance during manipulation was representative of a human uterus. All eight participants agreed that this model would be useful for training and device evaluation, as well as it being an effective overall simulation of hysteroscopic myomectomy.

In free-text responses, clinicians highlighted the model's spatial aspects, tissue deformation in response to manipulation, response to hydrodistension, and fibroid appearance. Suggested improvements included a more realistic tissue color and firmer attachment of the fibroid to the uterine wall to limit independent movement during manipulation. One respondent noted that the absence of bleeding limited simulation of changes in visualization during resection. In final comments, one expert participant with over 20 years of experience stated that this model was "one of the best models for intrauterine spatial relationships I have seen."

\subsection*{Dimensional and Biomechanical Assessment}

\textbf{Table \ref{tab:uterine_dimensions}} contains model dimensions and comparison to published human data \cite{chen2023uterineparameters}. 
The four models assessed were dimensionally comparable to human uterus measurements. 
All models were wider than human tissue, with a median width of 10.41cm (9.57–11.44) across. \newline

\begin{table}[htbp]
\centering
\caption{Dimensional comparison of the uterine models with
published measurements of the nonpregnant adult uterus.}
\label{tab:uterine_dimensions}
\resizebox{\textwidth}{!}{%
\begin{tabular}{lcccc}
\toprule
\textbf{Model} &
\textbf{Length (cm)} &
\textbf{Width (cm)} &
\textbf{AP dimension (cm)} &
\textbf{Wall thickness (cm)} \\
\midrule
1 & 6.21 & 9.57 & 3.25 & 1.69 \\
2 & 6.76 & 11.44 & 2.65 & 1.52 \\
3 & 6.87 & 10.93 & 2.50 & 1.55 \\
4 & 6.60 & 9.89 & 3.02 & 1.65 \\
\midrule
\textbf{Median (range)} &
6.68 (6.21--6.87) &
10.41 (9.57--11.44) &
2.83 (2.50--3.25) &
1.60 (1.52--1.69) \\
\midrule
\textbf{Human reference range} \cite{chen2023uterineparameters} &
3.3--6.3 &
3.4--6.8 &
3.0--5.5 &
1.0--3.3 \\
\bottomrule
\end{tabular}%
}
\begin{flushleft}
\footnotesize AP = anteroposterior dimension
\end{flushleft}
\end{table}

\begin{figure}[H]
    \centering
    \includegraphics[width=\textwidth]{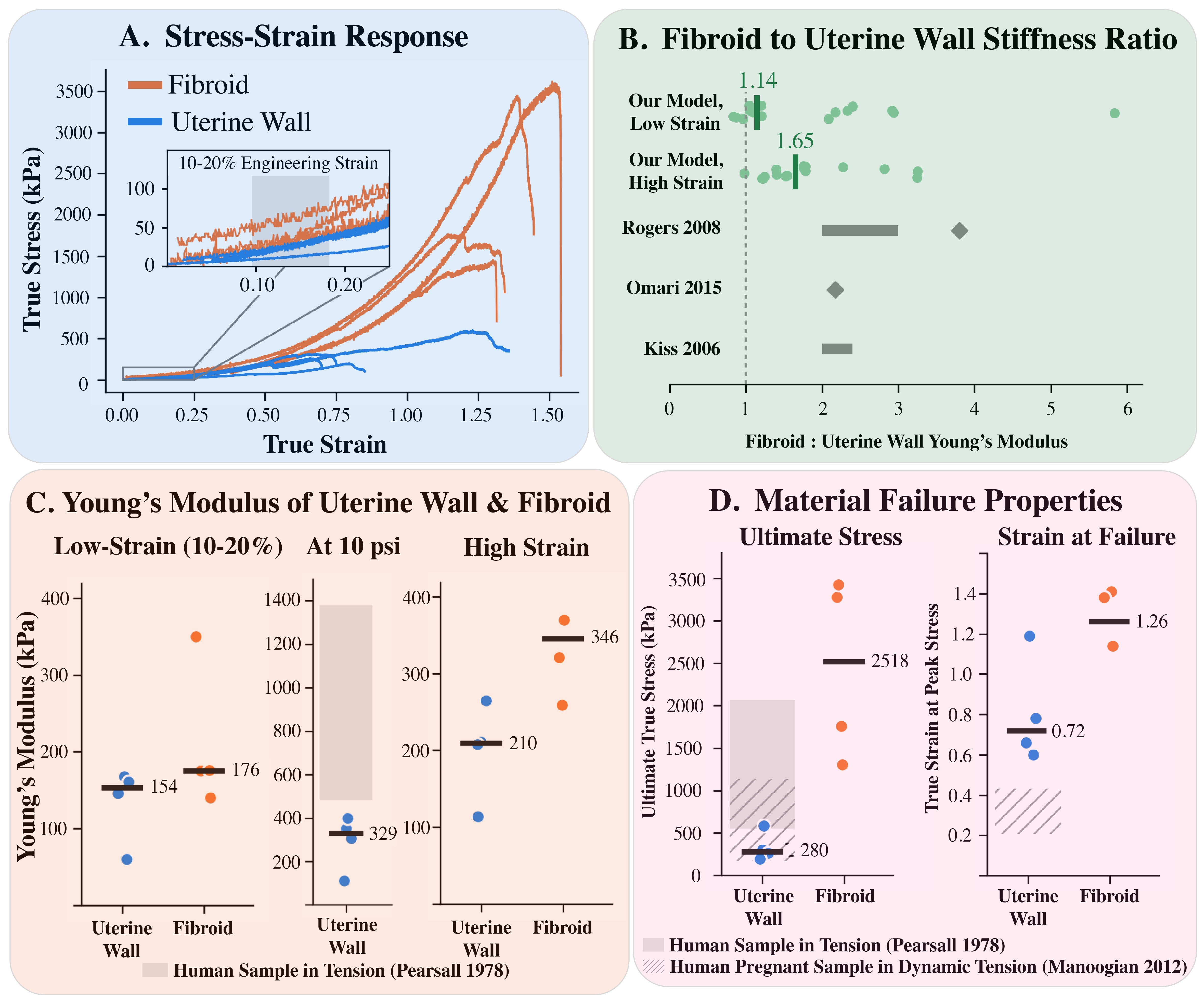}
    \caption{Material property testing results for four uterine wall and four hydrogel fibroid samples. (A) The stress-strain response is shown for both the uterine wall and the fibroid. (B) The fibroid to uterine wall stiffness ratio \cite{rogers2008,omari2015,kiss2006}, (C) the tangent modulus at 10 psi \cite{pearsall1978}, and (D)  the uterine wall ultimate stress \cite{pearsall1978,manoogian2012} and the uterine wall strain at failure \cite{manoogian2012} were all compared to reported values in literature.}
    \label{fig:material_properties}
\end{figure}

The stress-strain response of both the uterine wall and fibroid samples can be seen in \textbf{Figure \ref{fig:material_properties}A}. The uterine wall and fibroid had similar median Young's modulus values of 154 kPa (60--168) and 176 kPa (140--350), respectively, at low strains (\textbf{Figure \ref{fig:material_properties}C}). However, at high strains the fibroid was stiffer with a median modulus of 346 kPa (259--371) compared to the uterine wall at 210 kPa (114--265) (\textbf{Figure \ref{fig:material_properties}C}). 
The fibroid-uterine wall stiffness ratio was 1.14 at low strains and 1.65 at high strains (\textbf{Figure \ref{fig:material_properties}B}). These values are compared to adult uterus \cite{pearsall1978,rupp2001,dumitru2019,rogers2008,omari2015}. 

The fibroid was stronger and more extensible than the uterine wall. The median ultimate true stress of the uterine wall was 280 kPa (191--584), compared to the fibroid median ultimate true stress of 2,518 kPa (1,303--3,426) (\textbf{Figure \ref{fig:material_properties}D}). Additionally, the uterine wall failed at a median true strain of 0.72 (0.60--1.19), while the fibroid failed at a median true strain of 1.26 (1.14--1.41) (\textbf{Figure \ref{fig:material_properties}D}). 


\section*{Discussion}


Due to the high variability in human uterine sizes and properties, expert evaluation was imperative to validate this uterine model. All respondents considered the model useful for hysteroscopic training and device evaluation. 
The favorable ratings of cavity anatomy, fluid distension, and tissue handling support its use for practice with intrauterine visualization and instrument manipulation. The only participant to rate the visual environment as unfavorable noted that the lack of blood circulation limited the opportunity to react to visual changes in the cavity, which is a known limitation of ex vivo models. 

A key component of this model was the incorporation of a fibroid. A partially embedded fibroid allows users to practice identifying the dissection plane, applying traction, and controlling resection depth to preserve the uterine wall during myomectomy. All clinicians who rated the fibroid’s appearance considered it realistic and rated its consistency favorably. Two clinicians noted that the fibroid moved more freely relative to the wall than they would expect clinically. The relative movement is an intrinsic limitation of a multi-layered model designed from different materials. Further iterations of this model may benefit from a wider fibroid base or a tighter bond between fibroid and the surrounding tissue.

Across four models, the dimensions closely resembled human adult uterus. 
The model's larger width may be partially attributed to the additional tissue incorporated in the lateral suture lines to maintain a watertight seal. This model allows surgeons to move instruments in a manner that resembles realistic operative dimensions, which is crucial for training and device development.

The model's mechanical properties partially agreed with reported values from human samples. Our model represented similar fibroid-to-uterine wall behavior at high strain values, however, stiffness converged at low strains \cite{rogers2008,omari2015}. Likewise, our model was not as strong and stretched more than human uteri, potentially due to its multilayered construction \cite{pearsall1978,manoogian2012}. While these measurements are valuable for comparison, the failure modes measured are not often encountered clinically during fibroid resection. Even with differences in a subset of biomechanical properties, expert surgeons largely agreed that the tissue texture, tissue response to instruments, tissue resistance during manipulation, and fibroid consistency were accurate compared to what they experience clinically, indicating that the biomechanical differences did not affect perceived realism. 

An additional advantage of this model is the relatively low cost and straightforward assembly. 
Each model cost approximately \$35 in materials and required 1.5--2 hours to construct, excluding hydrogel curing time. Its low cost and ease of construction may facilitate incorporation into hysteroscopic training curricula and device development.

This study is not without limitations. The small number of surgeons limits our ability to assess differences in ratings based on hysteroscopic experience, although the high agreement among all surgeons supports the validation of this model. Additionally, prior validation studies support the use of a small number of experts to evaluate new simulation models \cite{roboticmyomectomy2024,turbt,pvaesd2023}. We compared the model with published human uterine values, and differences in specimen preparation, tissue orientation, and loading conditions may affect these comparisons. This ex vivo model also lacked vascular tissue, which limited assessment of visualization during resection.

\section*{Conclusion}

 In this study, we developed a low-cost uterine model made from porcine tissue with an embedded hydrogel fibroid to simulate the intrauterine surgical field for hysteroscopic myomectomy. Strong agreement from experienced surgeons indicates that this model is geometrically, visually, mechanically, and clinically comparable to human uterine tissue. These findings support further evaluation of the model for training and device testing during hysteroscopic myomectomy.



\newpage
\bibliographystyle{vancouver}          
\bibliography{refs}                    



\end{document}